\documentclass[preprint,12pt,number,sort&compress,nopreprintline]{elsarticle}
\usepackage{amsmath,amssymb}
\usepackage{bm,booktabs,multirow,array,microtype}
\usepackage[hidelinks]{hyperref}
\hypersetup{pdftitle={Quantum-Enhanced Latent Factorization of Tensors for Representation Learning from Neuronal Temporal Networks},pdfauthor={Qu Wang, Yongqing Li, Yaping He, Hao Wu}}
\begin{document}
\begin{frontmatter}
\title{Quantum-Enhanced Latent Factorization of Tensors\\for Representation Learning from\\Neuronal Temporal Networks}

\author[swu]{Qu Wang}
\author[tr]{Yongqing Li}
\author[swu]{Yaping He}
\author[swu]{Hao Wu\corref{cor}}
\ead{haowuf@swu.edu.cn}
\cortext[cor]{Corresponding author.}
\address[swu]{College of Computer and Information Science, Southwest University, Chongqing, China}
\address[tr]{Guizhou Tongren Data Vocational College, Tongren, Guizhou, China}

\begin{abstract}
In a neuronal temporal network, the strength of an interaction can change from one time window to the next. When few interactions are observed, latent factorization of tensors (LFT) can pool information across windows, but the standard multilinear predictor only multiplies matching factor coordinates. We introduce Quantum-Enhanced Latent Factorization of Tensors (QLFT) to model dependencies among coordinates while retaining a low-rank predictor. A shallow parameterized quantum circuit maps each factor row to a quantum state and couples its coordinates through a ring of controlled gates. We measure one observable per qubit and add the resulting vector to the original row. The two neuronal modes and the time mode share the circuit parameters, but each learns its own weight for this correction. We evaluated QLFT on the Epilepsy and Neuronal tensors at three training fractions using a three-qubit simulator. QLFT yielded smaller root mean squared and mean absolute errors than all five baselines in each setting. With 10\% of the known entries available for training, adding the circuit and fusion weights to a factorization with biases reduced root mean squared error by 1.07\% on Epilepsy and 3.11\% on Neuronal.
\end{abstract}

\end{frontmatter}
\thispagestyle{empty}

\section{Introduction}
How much information do two neurons share during a particular time window? If the interaction is missing from a recording, observations of the same pair at other times provide one source of evidence~\cite{MaoComplex,ref3,IEEE9839318,IEEE11535701}. Interactions involving either neuron in the same window provide another~\cite{ComplexGraphSurvey2024,FangRESCAL2024,IEEE10804824,IEEE11089982,IEEE9894115}. Stacking the interaction matrices in time order places both sources in a single third-order tensor \cite{DeepGraph2024,TemporalKG2024,LuoDynamic2022,WuHidden2021}. Its first two modes index the neurons and its third indexes the recording windows. A similar need to separate spatial patterns from temporal variation~\cite{PanMotion,ref6,IEEE10146198} arises in traffic analysis \cite{yang2026trafficreview,WuCauchy2025,IEEE10745883}. In neuronal recordings, the challenge is to estimate these patterns from only a small fraction of the possible neuron pairs and windows.

Latent factorization of tensors (LFT) assigns a short vector to each neuron in each role and to each time window~\cite{ZengFast2024,FederatedLFT2026}. In the canonical polyadic (CP) decomposition \cite{Kolda2009}, each coordinate of a neuronal vector interacts with the matching coordinates of the other two vectors. Extensions of LFT impose constraints on pairs of modes \cite{ALFT2026}, account for temporal relations \cite{TemporalRel2026,fang2025mtnt,LuoDepth2021}, or regularize factors at a finer scale \cite{wu2024finegrained,WuDiversified2022,WuFreq2021,IEEE8789688}. These choices change how the factors are estimated~\cite{WuDualPID,WuPID2022,WuControl2021,ZhangAcademic2025,IEEE9885025,IEEE11474269}. The multilinear predictor still combines their coordinates one component at a time~\cite{BatteryLFT2025}.

Nonlinear LFT relaxes this restriction by introducing nonlinear factor mappings or interaction functions~\cite{LiaoRecurrent2026,LuoNeuLFT2023,WuNeural2021,IEEE11220950,IEEE11811662,IEEE11082558}. Among representative approaches, Ahn et al.~\cite{NeAT2024} proposed NeAT, which applies neural networks to individual latent components and combines them additively to balance nonlinear expressiveness and interpretability. Liao et al.~\cite{Liao2024} developed ConvTR, using convolutional networks to capture nonlinear interactions among tensor-ring factors for sparse data recovery. Saragadam et al.~\cite{Saragadam2024} introduced DeepTensor, which incorporates deep-network priors into low-rank tensor decomposition while retaining the factorization backbone. Luo et al.~\cite{Luo2023} proposed LRTFR to extend discrete tensor factors to continuous functions, and Vemuri et al.~\cite{Vemuri2026} developed F-INR to parameterize functional tensor components with axis-specific neural networks. Attention \cite{AttentionNLFT2025,ref1,MultiAspectTucker2026,MaoVisibility,MaoAngular,LiWavelet,IEEE11793266} and convolutional or mode-aware modeling \cite{Wang2025,Wu2025Tucker,Liao2025TCCN,IEEE11372930,IEEE10035508} further enrich these representations. Although these neural approaches improve factor flexibility, their transformations mainly operate in classical Euclidean feature spaces~\cite{IEEE11082554,IEEE8802269}. Hyperbolic LFT explores a different geometry \cite{Hyperbolic2026}, motivating further investigation of alternative factor representation mechanisms.

\begin{figure}[!htbp]
	\centering
	\includegraphics[width=0.62\linewidth]{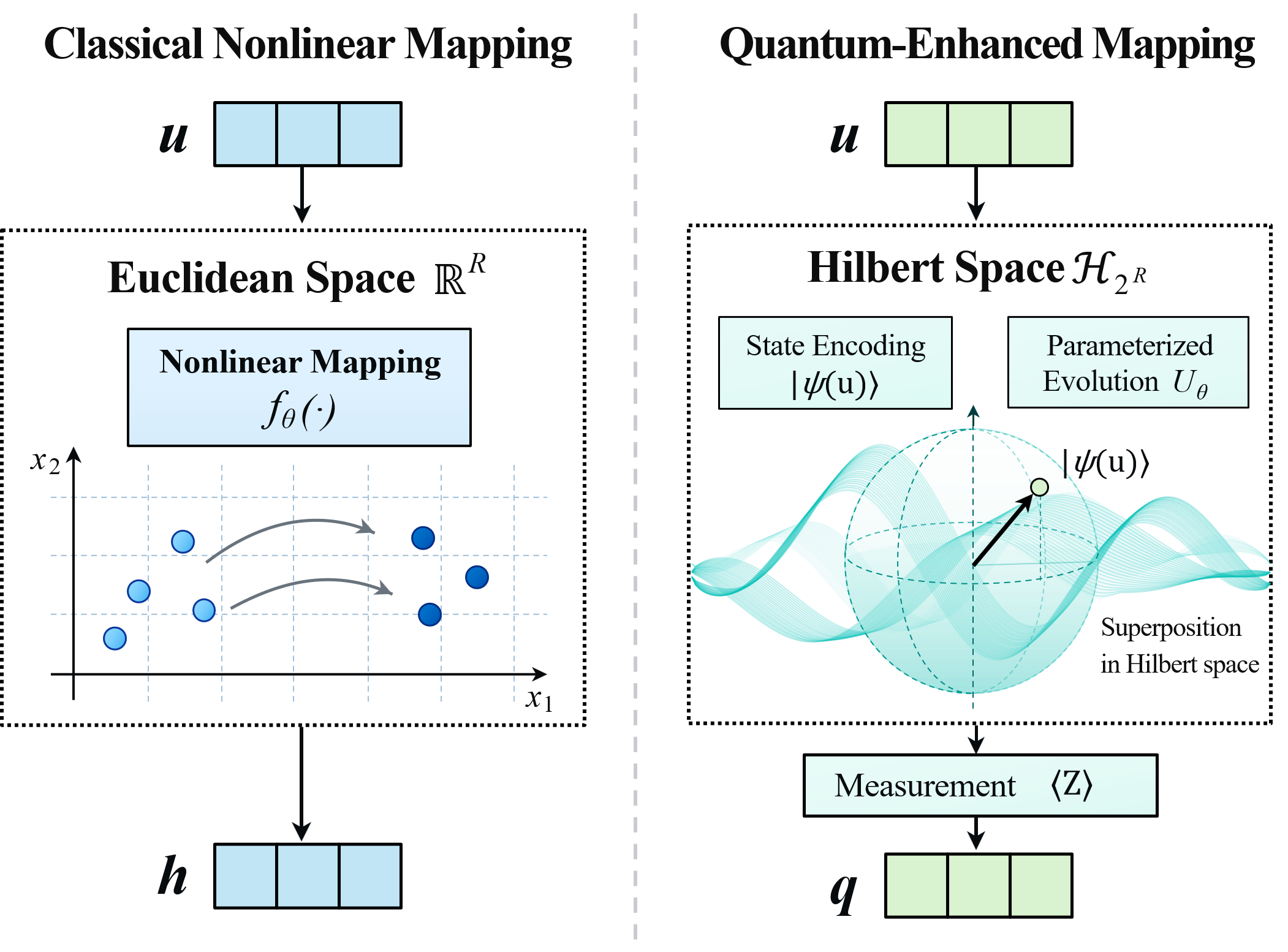}
	\caption{Comparison of nonlinear factor representation in Euclidean and Hilbert spaces. Classical nonlinear mapping operates in $\mathbb{R}^{R}$, whereas quantum enhancement encodes latent factors into quantum states in $\mathcal{H}_{2^{R}}$ for richer nonlinear representation.}
	\label{fig:space_comparison}
\end{figure}

Figure~\ref{fig:space_comparison} illustrates the alternative we investigate. We encode an $R$-dimensional factor row in the state of $R$ qubits. A circuit couples the qubits in a $2^R$-dimensional Hilbert space, so a measurement on one qubit can depend on several input coordinates. Reading out one value per qubit returns a vector of length $R$. This lets us add a nonlinear correction to each row without changing the number of components in the CP predictor.

Our model, Quantum-Enhanced Latent Factorization of Tensors (QLFT), shares a single shallow circuit across the three modes. Each training triple contributes to the same set of rotation angles. A neuron and a time window play different roles in a prediction, however, and may benefit from different amounts of correction. We therefore learn a separate fusion weight for each mode while retaining all three original rows.

To assess how much the circuit contributes, we compare QLFT with a factorization that already includes neuronal and temporal biases. This comparison separates the effect of adding the circuit and fusion weights from the improvement due to the offsets alone.

\section{Preliminaries}
\subsection{Notation}
Let $I$ and $J$ index the two neuronal modes and let $K$ index the time windows. The slice $\mathbf{X}_{::k}$ records the interactions in window $k$. Its entry $x_{ijk}$ gives the measured interaction between neurons $i$ and $j$, and $\widehat{x}_{ijk}$ is the corresponding estimate. We denote the set of observed index triples by $\Lambda\subseteq I\times J\times K$. The fit distinguishes missing entries from measured zeros~\cite{WuBattery2026,WangNILM2025,IEEE9730793}.

\subsection{Problem Formulation}

In a rank-$R$ CP model \cite{Kolda2009,TensorSVD2024}, each component describes a pattern across neuron pairs and a time course that scales that pattern. With $\circ$ denoting the outer product, the reconstruction takes the form
\begin{equation}
	\widehat{\mathbf{X}}=\sum_{r=1}^{R}\mathrm{A}_{:r}\circ\mathrm{B}_{:r}\circ\mathrm{C}_{:r},
	\label{eq:cp_prelim}
\end{equation}
where the subscript $:r$ selects column $r$. The factor matrices $\mathrm{A}$, $\mathrm{B}$, and $\mathrm{C}$ each have $R$ columns and one row per index in $I$, $J$, and $K$, respectively. We write $\bm{a}_i$, $\bm{b}_j$, and $\bm{c}_k$ for these rows expressed as column vectors. For a fixed pair $(i,j)$, the product $a_{ir}b_{jr}$ specifies how strongly component $r$ contributes as its temporal coefficient $c_{kr}$ varies. Summing over components gives
\begin{equation}
	\widehat{x}_{ijk}=\sum_{r=1}^{R}a_{ir}b_{jr}c_{kr}.
	\label{eq:cp_entry_prelim}
\end{equation}

For training indices $\Lambda_{\mathrm{tr}}\subseteq\Lambda$, the least-squares fit minimizes
\begin{equation}
	\varepsilon
	=\sum_{(i,j,k)\in\Lambda_{\mathrm{tr}}}
	\left(
	x_{ijk}-\sum_{r=1}^{R}a_{ir}b_{jr}c_{kr}
	\right)^2.
	\label{eq:lft_objective_prelim}
\end{equation}
Several approaches stabilize this fit when observations are sparse~\cite{BNTC2025,RobustSignalLFA2025,FederatedSignal2026,IEEE9310663,IEEE10179251}. Sparsity penalties constrain the factors \cite{LowRankCompletion2024}, while neighborhood and spatiotemporal regularizers link related entries \cite{SamplingQoS2026,wu2026spatiotemporal,IEEE8941240,IEEE10072010}. Other models incorporate adaptive biases \cite{AdaptiveBiasLFT2025,TangTucker2024,LuoQoS2020,ChenMomentum2021,wang2025biasedblockterm}, dual temporal regularization \cite{DualTemporalFuzzyLFT2026}, or elastic-net penalties \cite{ElasticNetLFT2026,IEEE8361354}. We focus on how the rows enter \eqref{eq:cp_entry_prelim} once they have been selected for a given triple.

\section{Methodology}

\begin{figure}[!htbp]
	\centering
	\includegraphics[width=0.99\textwidth]{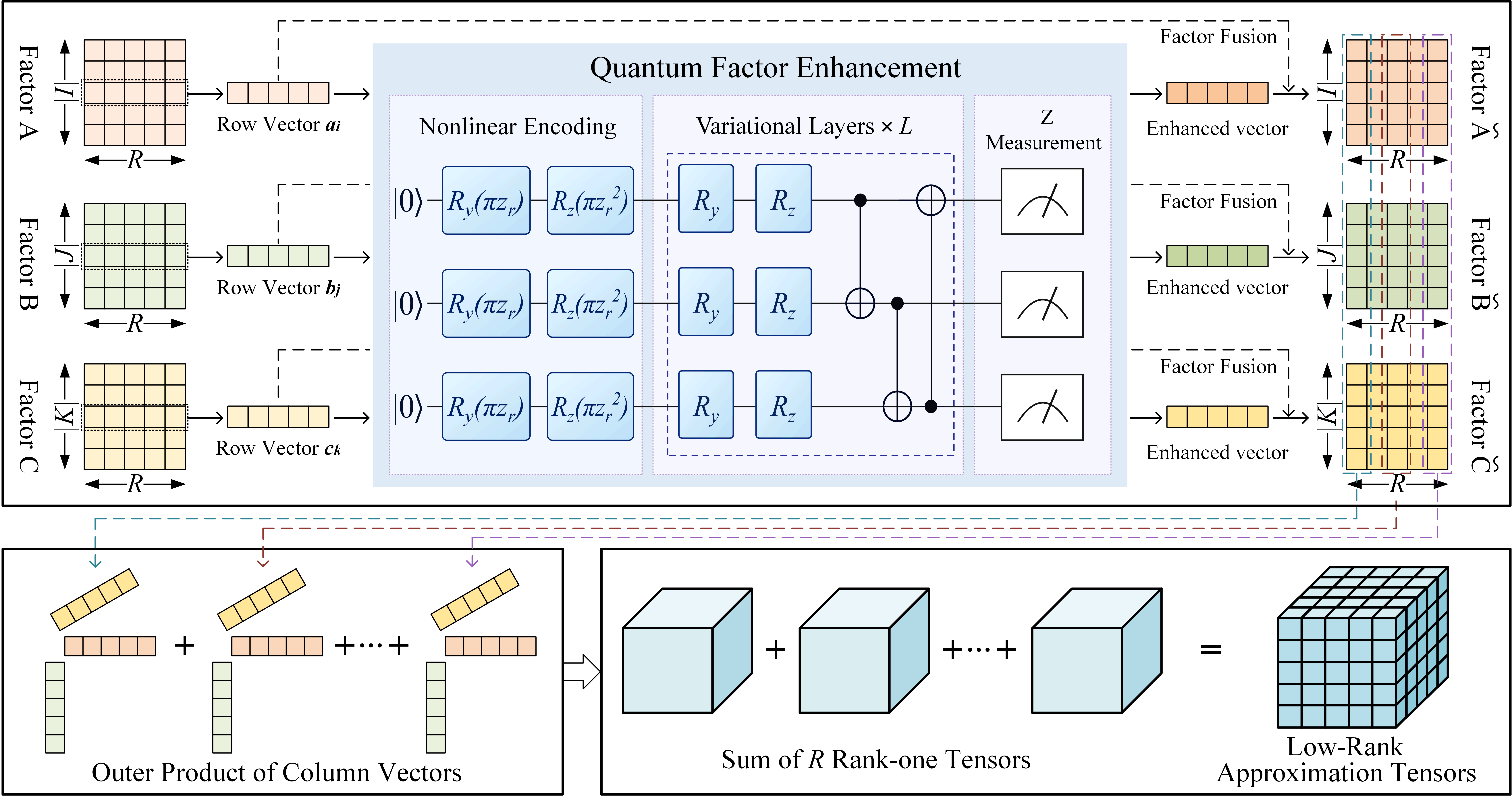}
	\caption{Overview of the proposed QLFT framework. Latent factor rows from the three tensor modes are processed by a shared $R$-qubit quantum module, fused with the corresponding classical factors, and then used for low-rank tensor reconstruction.}
	\label{fig:QLFT}
\end{figure}

Figure~\ref{fig:QLFT} traces the prediction for one triple $(i,j,k)$. The model retrieves $\bm{a}_i$, $\bm{b}_j$, and $\bm{c}_k$, applies the same quantum circuit to each row separately, and combines each output with its input. The three resulting vectors enter the CP predictor together with a bias for each index.

\subsection{Shared Quantum Factor Enhancement}

Graph-based models use relations between entities to couple spatial and temporal features \cite{DynamicGraphMixer2025,STGNNLFT2026,MaoSim}. In QLFT, the circuit couples coordinates within a single factor row. Let $\bm{u}=[u_1,\ldots,u_R]^\top$ stand for any of the three rows. We set $z_r=\tanh(u_r)$ to bound the rotation angles. Initializing all $R$ qubits in $|0\rangle$ gives the encoded state
\begin{equation}
	|\psi_{\mathrm{enc}}(\bm{u})\rangle=
	\prod_{r=1}^{R}
	R_z^{(r)}(\pi z_r^2)
	R_y^{(r)}(\pi z_r)
	|\bm{0}\rangle.
	\label{eq:encoding}
\end{equation}
Here, $R_y(\pi z_r)$ encodes the signed factor coordinate, while $R_z(\pi z_r^2)$ introduces an additional nonlinear dependence on its magnitude. The resulting state lies in the Hilbert space $\mathcal{H}_{2^R}$ and is subsequently processed by parameterized quantum evolution.

An $L$-layer variational circuit processes the encoded state. Each layer $\ell$ applies trainable $R_y$ and $R_z$ rotations, followed by a fixed CNOT ring $\mathcal{E}$ coupling neighboring qubits. The layer and full transformations are
\begin{align}
	\mathcal{V}_{\ell}(\bm{\theta}_{\ell})
	&=\mathcal{E}\prod_{r=1}^{R}
	R_z^{(r)}(\theta^{z}_{\ell r})
	R_y^{(r)}(\theta^{y}_{\ell r}),\\
	\mathcal{V}_{\bm{\theta}}
	&=\mathcal{V}_{L}(\bm{\theta}_{L})\cdots
	\mathcal{V}_{1}(\bm{\theta}_{1}).
	\label{eq:variational}
\end{align}
All factor rows share the angles $\bm{\theta}$, including rows from different modes. Applying the layers in sequence gives
\[
|\psi(\bm{u})\rangle=\mathcal{V}_{\bm{\theta}}|\psi_{\mathrm{enc}}(\bm{u})\rangle.
\]

We read out the expectation of the Pauli-$Z$ observable on each qubit \cite{QMLReview2024}. For qubit $r$, the corresponding coordinate is
\begin{equation}
	[Q_{\bm{\theta}}(\bm{u})]_r =
	\langle\psi(\bm{u})|Z_r|\psi(\bm{u})\rangle.
	\label{eq:quantumfeature}
\end{equation}
Each expectation lies in $[-1,1]$. The circuit thus returns $R$ bounded values, even though its state has $2^R$ amplitudes. The output fits the original factor row without a learned projection.

\subsection{Dual-Factor Fusion and Joint Optimization}

For mode $m\in\{1,2,3\}$, we add the measured vector to the original row with a learned weight,
\begin{equation}
	\widetilde{\bm{u}}^{(m)}
	=\bm{u}^{(m)}+\alpha_m Q_{\bm{\theta}}(\bm{u}^{(m)}),
	\quad
	\alpha_m=\sigma(\rho_m),
	\label{eq:fusion}
\end{equation}
where $\sigma$ is the sigmoid function and $\rho_m$ is a scalar shared by all rows in mode $m$. The original row enters with unit weight. By \eqref{eq:quantumfeature}, the magnitude of the correction to any coordinate is at most $\alpha_m$. We denote the resulting rows by $\widetilde{\bm{a}}_i$, $\widetilde{\bm{b}}_j$, and $\widetilde{\bm{c}}_k$. To account for systematic differences among neurons and time windows, we also fit a separate offset for each index~\cite{IEEE8000141}. The prediction becomes
\begin{equation}
	\widehat{x}_{ijk}
	=\sum_{r=1}^{R}\widetilde{a}_{ir}\widetilde{b}_{jr}\widetilde{c}_{kr}
	+b_i^{(1)}+b_j^{(2)}+b_k^{(3)}.
	\label{eq:prediction}
\end{equation}

Let $\Theta$ collect the three factor matrices, the bias vectors $\bm{b}^{(m)}$, the circuit angles $\bm{\theta}$, and the three fusion logits $\rho_m$. We fit all of them to the training observations by minimizing
\begin{equation}
	\mathcal{L}(\Theta)=
	\sum_{(i,j,k)\in\Lambda_{\mathrm{tr}}}
	\bigl(x_{ijk}-\widehat{x}_{ijk}(\Theta)\bigr)^2,
	\label{eq:objective}
\end{equation}
where $\widehat{x}_{ijk}(\Theta)$ is given by \eqref{eq:prediction}.

Existing factorization methods~\cite{IEEE10605988,IEEE9615494} use proximal ADMM \cite{Liao2025,IEEE10084419}, Nesterov acceleration \cite{FuzzyNesterov2026,IEEE10284910,IEEE10458268,IEEE9395692}, or parallel optimization \cite{hu2025comprehensive,HuScalable2026,LiuGPU2024,liao2025localsearch,IEEE10141874}, including distributed second-order updates \cite{DistributedSecondOrder2024} and asynchronous gradient updates \cite{hu2026asynchronous}. We train QLFT with Adam. Within each mini-batch, the error for a triple propagates through the products of the three factor entries and the additive biases. The gradients from all three modes accumulate in the shared circuit angles, while each fusion logit receives gradients only through its own mode.

\subsection{Model Complexity Analysis}

The three factor matrices and mode-wise biases contain $(R+1)(|I|+|J|+|K|)$ trainable parameters. The shared circuit introduces $2LR$ parameters, and dual-factor fusion adds three mode-specific logits. The total is therefore
\begin{equation}
	P_{\mathrm{QLFT}}=(R+1)(|I|+|J|+|K|)+2LR+3.
	\label{eq:parametercount}
\end{equation}
The parameter count depends on how the tensor is represented~\cite{chen2025adaptivepid,CaoRank,IEEE11622629}. Tensor rings \cite{wang2026biasedtr,WangRing2024} replace factor matrices with linked cores, while model compression methods \cite{he2026lftsurvey,he2027losslesscnn,HeResidualViT} use, for example, Tucker \cite{he2026adaptivetucker} or orthogonal decompositions \cite{he2026tensororthogonal}. In QLFT, the additional $2LR+3$ parameters depend only on rank and depth. Adding a time window requires a new row of $\mathrm{C}$ and one bias, with no change to the circuit.

The cost of simulating the circuit grows faster than the parameter count. For each triple, a forward pass uses $O(LR)$ gates across the three rows and $O(R)$ arithmetic operations for fusion and reconstruction. Simulating each gate on a state vector of length $2^R$ gives a forward cost of $O(|\Lambda_{\mathrm{tr}}|LR2^R)$ per pass through the training set.

\section{Experiments}
\subsection{Experimental Setup}
\subsubsection{Datasets}
Pedreschi et al.~\cite{Pedreschi2022} provide two tensors of information sharing between neurons, Epilepsy ($D1$) and Neuronal ($D2$). Table~\ref{tab:datasets} shows that $D1$ covers more than twice as many time windows as $D2$ but contains fewer measured interactions. Averaged over windows, the two tensors contain about 47 and 122 observations per window, respectively.

\begin{table}[!htbp]
	\centering
	\caption{Statistics of the two neuronal temporal tensors.}
	\label{tab:datasets}
	\renewcommand{\arraystretch}{1.15}
	\begin{tabular}{lccc}
		\toprule
		Dataset & Tensor size & Known elements & Density \\
		\midrule
		$D1$ & $50\times51\times82$ & 3,890 & $1.86\times10^{-2}$ \\
		$D2$ & $65\times67\times38$ & 4,641 & $2.80\times10^{-2}$ \\
		\bottomrule
	\end{tabular}
\end{table}

For each tensor, we reserve disjoint subsets of the observed triples for fitting, model selection, and testing. We denote these by $\Lambda_{\mathrm{tr}}$, $\Lambda_{\mathrm{val}}$, and $\Lambda_{\mathrm{te}}$. The suffixes $.1$, $.2$, and $.3$ in the setting labels indicate that 10\%, 20\%, and 30\% of the known entries are used for fitting. Within each setting we keep the split fixed across methods and random seeds.

\subsubsection{Implementation Details}
We used PyTorch to train QLFT and PennyLane to simulate the circuit. The simulator (\texttt{default.qubit}) used three qubits, one for each CP component. We set the circuit depth to $L=3$. Each Adam update used 64 training triples and a step size of $0.01$. We stopped training after 15 epochs without a decrease in validation RMSE or upon reaching epoch 200. For each run, we used the checkpoint with the smallest validation RMSE to predict the held-out entries.

\subsubsection{Evaluation Metrics}
For each test triple let $e_{ijk}=\widehat{x}_{ijk}-x_{ijk}$ and write $n=|\Lambda_{\mathrm{te}}|$. We report the root mean squared error (RMSE) and mean absolute error (MAE),
\begin{align*}
	\mathrm{RMSE} &= \left(\frac{1}{n}\sum_{(i,j,k)\in\Lambda_{\mathrm{te}}} e_{ijk}^{2}\right)^{1/2},\\
	\mathrm{MAE} &= \frac{1}{n}\sum_{(i,j,k)\in\Lambda_{\mathrm{te}}}|e_{ijk}|.
\end{align*}
Squaring the residuals gives large errors more influence on RMSE. MAE assigns equal weight to each unit of absolute error. We compute both metrics for each run before averaging across seeds.

\subsubsection{Compared Methods}
We compare QLFT with five methods. CP uses the same rank as QLFT and provides a reference for the unmodified multilinear predictor. FCTN \cite{Zheng2021} connects each pair of tensor cores, allowing a different pattern of interactions among modes. The other three methods introduce nonlinear structure. F-INR \cite{Vemuri2026} learns a function for each axis, DeepTensor \cite{Saragadam2024} uses neural networks to impose a prior on the factors, and LRTFR \cite{Luo2023} extends the factor representation to continuous coordinates.

\subsection{Reconstruction at Different Training Fractions}
Table~\ref{tab:main_comparison} gives the test errors for all six settings. QLFT ranks first on both metrics in each setting. The closest competitor changes with the training fraction. LRTFR ranks second on both networks at 10\%. DeepTensor overtakes it at 20\% on $D2$ and at 30\% on $D1$. We therefore measure the relative reduction in error against the best competing mean in each row, using that mean as the denominator.

\begin{table}[!htbp]
	\centering
	\caption{Test errors by training fraction (mean $\pm$ standard deviation across seeds). Bold type marks the lowest mean in each row and underlining marks the runner-up.}
	\label{tab:main_comparison}
	\renewcommand{\arraystretch}{1.15}
	\fontsize{8}{10}\selectfont\setlength{\tabcolsep}{2.7pt}\thinmuskip=1mu\medmuskip=1mu
	\resizebox{\linewidth}{!}{%
    \begin{tabular}{@{}cccccccc@{}}
		\toprule
		Dataset & Metric & CP & FCTN & F-INR & DeepTensor & LRTFR & QLFT \\
		\midrule
		\multirow{2}{*}{$D1.1$} & RMSE & $0.3828 \pm 0.0034$ & $0.3892 \pm 0.0031$ & $0.3705 \pm 0.0028$ & $0.3858 \pm 0.0032$ & \underline{$0.3659 \pm 0.0025$} & $\bm{0.3595 \pm 0.0011}$ \\
		& MAE & $0.2910 \pm 0.0027$ & $0.2974 \pm 0.0028$ & $0.2852 \pm 0.0024$ & $0.2939 \pm 0.0026$ & \underline{$0.2842 \pm 0.0022$} & $\bm{0.2705 \pm 0.0013}$ \\
		\midrule
		\multirow{2}{*}{$D1.2$} & RMSE & $0.3905 \pm 0.0036$ & $0.3907 \pm 0.0033$ & $0.3655 \pm 0.0027$ & $0.3746 \pm 0.0030$ & \underline{$0.3638 \pm 0.0024$} & $\bm{0.3476 \pm 0.0022}$ \\
		& MAE & $0.2949 \pm 0.0028$ & $0.2953 \pm 0.0027$ & $0.2780 \pm 0.0023$ & $0.2816 \pm 0.0025$ & \underline{$0.2759 \pm 0.0021$} & $\bm{0.2574 \pm 0.0020}$ \\
		\midrule
		\multirow{2}{*}{$D1.3$} & RMSE & $0.3903 \pm 0.0035$ & $0.3901 \pm 0.0032$ & $0.3647 \pm 0.0028$ & \underline{$0.3567 \pm 0.0024$} & $0.3575 \pm 0.0025$ & $\bm{0.3417 \pm 0.0017}$ \\
		& MAE & $0.2948 \pm 0.0029$ & $0.2940 \pm 0.0027$ & $0.2769 \pm 0.0024$ & \underline{$0.2693 \pm 0.0021$} & $0.2724 \pm 0.0022$ & $\bm{0.2536 \pm 0.0022}$ \\
		\midrule
		\multirow{2}{*}{$D2.1$} & RMSE & $0.5813 \pm 0.0054$ & $0.5802 \pm 0.0051$ & $0.5455 \pm 0.0046$ & $0.5568 \pm 0.0048$ & \underline{$0.5275 \pm 0.0040$} & $\bm{0.4961 \pm 0.0004}$ \\
		& MAE & $0.5121 \pm 0.0048$ & $0.5108 \pm 0.0046$ & $0.4603 \pm 0.0040$ & $0.4540 \pm 0.0039$ & \underline{$0.4267 \pm 0.0035$} & $\bm{0.3910 \pm 0.0015}$ \\
		\midrule
		\multirow{2}{*}{$D2.2$} & RMSE & $0.5834 \pm 0.0056$ & $0.5794 \pm 0.0052$ & $0.5509 \pm 0.0047$ & \underline{$0.5157 \pm 0.0041$} & $0.5177 \pm 0.0042$ & $\bm{0.4906 \pm 0.0007}$ \\
		& MAE & $0.5161 \pm 0.0049$ & $0.5093 \pm 0.0047$ & $0.4678 \pm 0.0041$ & \underline{$0.4064 \pm 0.0034$} & $0.4233 \pm 0.0036$ & $\bm{0.3890 \pm 0.0010}$ \\
		\midrule
		\multirow{2}{*}{$D2.3$} & RMSE & $0.5381 \pm 0.0049$ & $0.5528 \pm 0.0050$ & $0.5476 \pm 0.0048$ & \underline{$0.4890 \pm 0.0038$} & $0.5044 \pm 0.0040$ & $\bm{0.4813 \pm 0.0021}$ \\
		& MAE & $0.4313 \pm 0.0038$ & $0.4418 \pm 0.0040$ & $0.4670 \pm 0.0041$ & \underline{$0.3973 \pm 0.0032$} & $0.4121 \pm 0.0035$ & $\bm{0.3808 \pm 0.0025}$ \\
		\bottomrule
	\end{tabular}}
\end{table}

At 10\%, the difference between QLFT and LRTFR is larger on $D2$. On $D1.1$, QLFT reduces RMSE by $1.75\%$ and MAE by $4.82\%$. On $D2.1$, the reductions reach $5.95\%$ and $8.37\%$, respectively. Against CP, the corresponding RMSE reductions are $6.09\%$ and $14.66\%$, but this comparison includes the effect of fitting mode-wise biases. We examine the contribution of these biases separately in Section~\ref{sec:ablation}.

The two networks differ in how the margin changes as more observations become available. On $D1$, the RMSE of QLFT falls from $0.3595$ through $0.3476$ to $0.3417$. Most of the decline occurs between 10\% and 20\%, when LRTFR changes little. The relative RMSE reduction over the closest competitor thus widens from $1.75\%$ to $4.45\%$ and reaches $4.21\%$ at 30\%. Over the full range, QLFT reduces its own RMSE by $4.95\%$ and MAE by $6.25\%$.

On $D2$, the margin narrows even as the estimates improve. From $D2.1$ to $D2.3$, the RMSE of DeepTensor falls by $12.18\%$, compared with $2.98\%$ for QLFT. By $D2.3$ the difference between the two methods is $1.57\%$ in RMSE and $4.15\%$ in MAE. Part of this narrowing reflects the change in the leading baseline. If we keep LRTFR as the reference throughout, the RMSE advantage on $D2$ declines more gradually, from $5.95\%$ to $5.23\%$ and then to $4.58\%$.

The fraction of known entries used for training also has a different interpretation on the two networks. At 10\%, $D1$ supplies about five training observations per window on average and $D2$ supplies twelve. The training fraction alone therefore gives an incomplete picture of data sparsity.

On $D2.1$ the mean RMSE gap between LRTFR and QLFT is $0.0314$, while the standard deviations across seeds are $0.0040$ and $0.0004$, respectively. On $D2.3$ the gap to DeepTensor is only $0.0077$, with standard deviations of $0.0038$ for DeepTensor and $0.0021$ for QLFT. Since all seeds use the same split, these deviations describe variation in fitting a given training set. They do not measure sensitivity to the choice of held-out interactions.

\subsection{Ablation Study}\label{sec:ablation}

Table~\ref{tab:component_ablation} separates two changes to the CP predictor at the lowest training fraction. LFT is the CP baseline, LFT+B adds the three sets of biases, and QLFT-B adds the circuit and fusion weights without biases. The full model includes both changes.

\begin{table}[!htbp]
	\centering
	\caption{Effect of biases and circuit enhancement at a 10\% training fraction.}
	\label{tab:component_ablation}
		\renewcommand{\arraystretch}{1.15}
	\begin{tabular}{lcccc}
			\toprule
			& \multicolumn{2}{c}{$D1.1$} & \multicolumn{2}{c}{$D2.1$} \\
			\cmidrule(lr){2-3}\cmidrule(lr){4-5}
			Method & RMSE & MAE & RMSE & MAE \\
			\midrule
			LFT & 0.3828 & 0.2910 & 0.5813 & 0.5121 \\
			LFT+B & 0.3634 & 0.2764 & 0.5120 & 0.4197 \\
			QLFT-B & 0.3744 & 0.2821 & 0.5241 & 0.4260 \\
			QLFT & \textbf{0.3595} & \textbf{0.2705} & \textbf{0.4961} & \textbf{0.3910} \\
			\bottomrule
	\end{tabular}
\end{table}

The biases account for much of the difference between CP and QLFT. With no circuit, adding biases lowers RMSE by $5.07\%$ on $D1.1$ and $11.92\%$ on $D2.1$. A single offset for a neuron affects every prediction involving that neuron in the same mode. Likewise, a temporal offset shifts all predictions in one window. These terms can therefore capture variation shared by many triples without using a rank-one component to represent it.

The circuit still improves the fit after these offsets are included. Relative to LFT+B, QLFT reduces RMSE by $1.07\%$ on $D1.1$ and $3.11\%$ on $D2.1$. The corresponding MAE reductions are $2.13\%$ and $6.84\%$. Without biases, the RMSE reductions from LFT to QLFT-B are larger, at $2.19\%$ and $9.84\%$. Thus the gain from one component depends on whether the other is present. Adding their individual reductions would overstate the improvement of the full model.

Tables~\ref{tab:main_comparison} and~\ref{tab:component_ablation} show why the choice of baseline matters. Even without a circuit, LFT+B yields a lower RMSE than LRTFR on both $D1.1$ ($0.3634$ versus $0.3659$) and $D2.1$ ($0.5120$ versus $0.5275$). On $D2.1$, the gap between LRTFR and LFT+B is $0.0155$, nearly half the RMSE difference of $0.0314$ between LRTFR and QLFT. The remaining $0.0159$ is the gain from adding the circuit and fusion weights to LFT+B while keeping the rank and bias structure unchanged.

\subsection{Fusion Weight Analysis}

\begin{figure}[!htbp]
	\centering
	\includegraphics[width=0.63\linewidth]{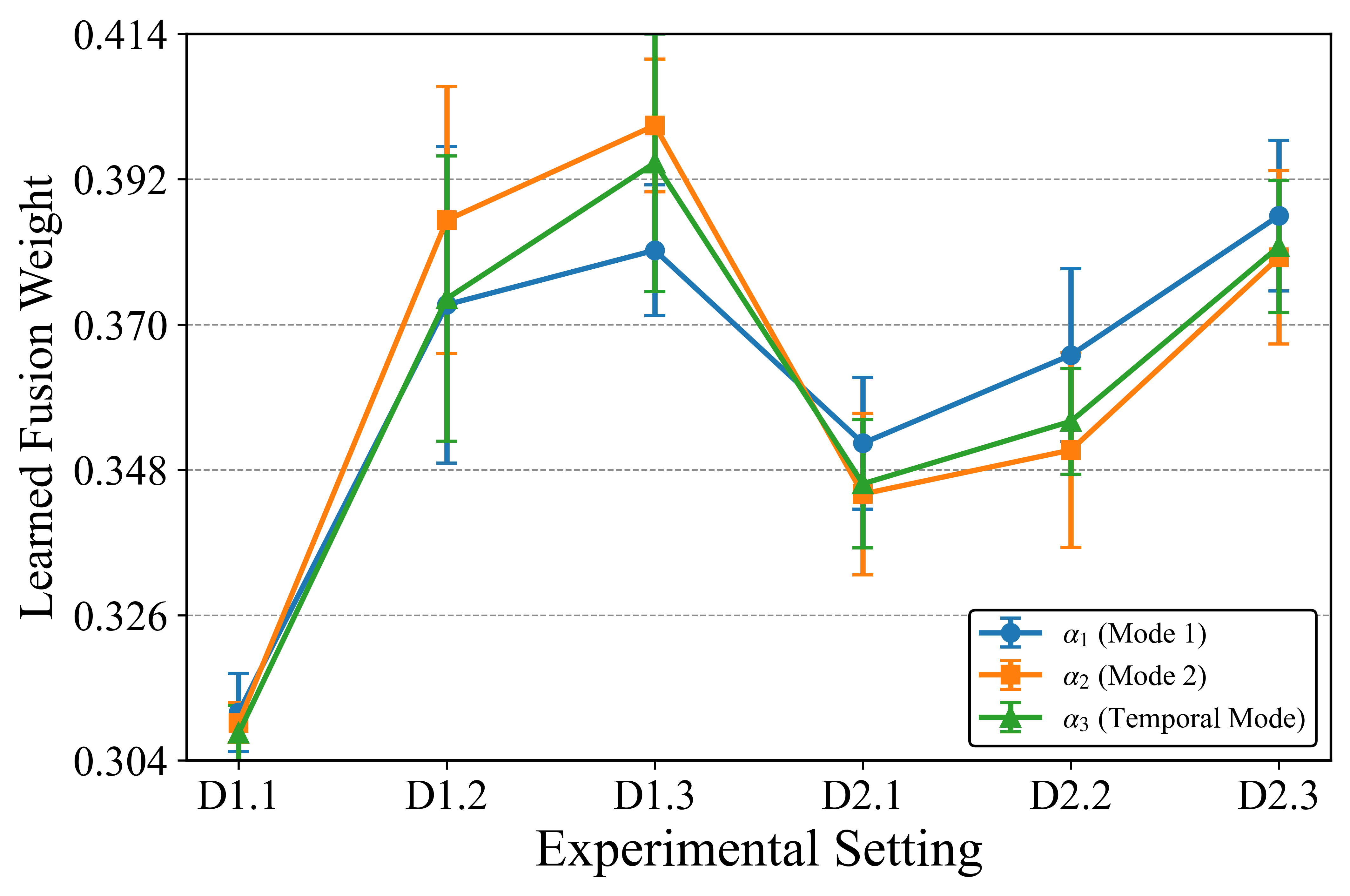}
	\caption{Learned mode-wise fusion weights under different experimental settings.}
	\label{fig:fusion_weights}
\end{figure}

All three fusion weights rise with the training fraction on both networks (Fig.~\ref{fig:fusion_weights}). At 30\%, the second neuronal mode has the largest mean weight on $D1$, whereas the first neuronal mode has the largest on $D2$. The clearest change on $D1$ occurs between 10\% and 20\%. At the lower fraction all three weights lie close to $0.31$. At the higher fraction the weight on the second neuronal mode approaches $0.39$, while the other two are near $0.37$. Several error bars overlap, so the ordering of the means alone gives little evidence for a consistent preference for a particular neuronal mode.

A larger weight does not by itself imply a larger reduction in error. For example, the weights on $D2$ rise as the RMSE gap to the best baseline narrows. Equation~\eqref{eq:fusion} explains the distinction. The actual change to a row depends on both the weight and the measured vector, and the effect on a prediction also depends on the other two rows in \eqref{eq:prediction}.

\subsection{Parameter Cost}
For $R=L=3$, the circuit contributes 18 rotation angles and the fusion step adds three scalars. Equation~\eqref{eq:parametercount} gives 753 parameters on $D1$ and 701 on $D2$, compared with 732 and 680 for LFT+B. Sharing the circuit therefore increases the parameter count by $2.87\%$ and $3.09\%$, respectively. For comparison, assigning a separate circuit to each mode at the same depth would require 54 angles in place of 18. Sharing saves 36 trainable parameters, although the model must still evaluate the circuit on each of the three input rows. At this rank, each additional layer introduces six angles, regardless of the number of neurons or time windows.

\section{Conclusion}
QLFT reconstructs missing neuronal interactions by applying a shared quantum circuit to the latent factors and learning a separate fusion weight for each tensor mode. With 21 additional trainable parameters, QLFT achieved the lowest mean RMSE and MAE on both networks at all three training fractions. When training used 10\% of the observed entries, neuronal and temporal biases accounted for much of the improvement over CP. Adding the circuit and fusion weights to this biased model further reduced MAE by $2.13\%$ on $D1$ and $6.84\%$ on $D2$. These three-qubit simulations leave open how accuracy and runtime scale with rank. We plan to adapt the connections between qubits to the structure of the tensor network and test whether this design captures richer interactions at the same circuit depth.

\section*{Acknowledgment}
This work was supported by the Fundamental and Interdisciplinary Disciplines Breakthrough Plan of the Ministry of Education of China under Grant JYB2025XDXM701.

\setlength{\bibsep}{3pt}
\bibliographystyle{elsarticle-num}
\bibliography{references}
\end{document}